\documentclass[10pt,twocolumn,letterpaper]{article}

\usepackage[pagenumbers]{cvpr} 

\newcommand{\Ours}{Memo3R}

\definecolor{cvprblue}{rgb}{0.21,0.49,0.74}
\usepackage[pagebackref,breaklinks,colorlinks,allcolors=cvprblue]{hyperref}
\usepackage{capt-of}
\usepackage{wrapfig, capt-of}
\usepackage{multirow}
\usepackage{xspace}
\usepackage{wrapfig}
\usepackage{wrapfig}
\usepackage[normalem]{ulem}

\def\confName{CVPR}
\def\confYear{2027}

\title{Memory Matters: A Diagnostic Memory Benchmark for Online 3D Reconstruction}

\author{Zhipeng Du\textsuperscript{1} \hspace{0.8em}  Jan Eric Lenssen\textsuperscript{2,3}  \hspace{0.8em}  Hakan Bilen\textsuperscript{1}\\
{\tt\small \{zhipeng.du,h.bilen\}@ed.ac.uk \quad jlenssen@mpi-inf.mpg.de}\vspace{0.2cm}\\
 \textsuperscript{1}University of Edinburgh \quad \textsuperscript{2}Max Planck Institute for Informatics, SIC \quad\textsuperscript{3}Saarland University, SIC\\
}

\begin{document}


\twocolumn[{%
\renewcommand\twocolumn[1][]{#1}%
\maketitle
\begin{minipage}{\textwidth}
    \centering
    \includegraphics[width=\linewidth]{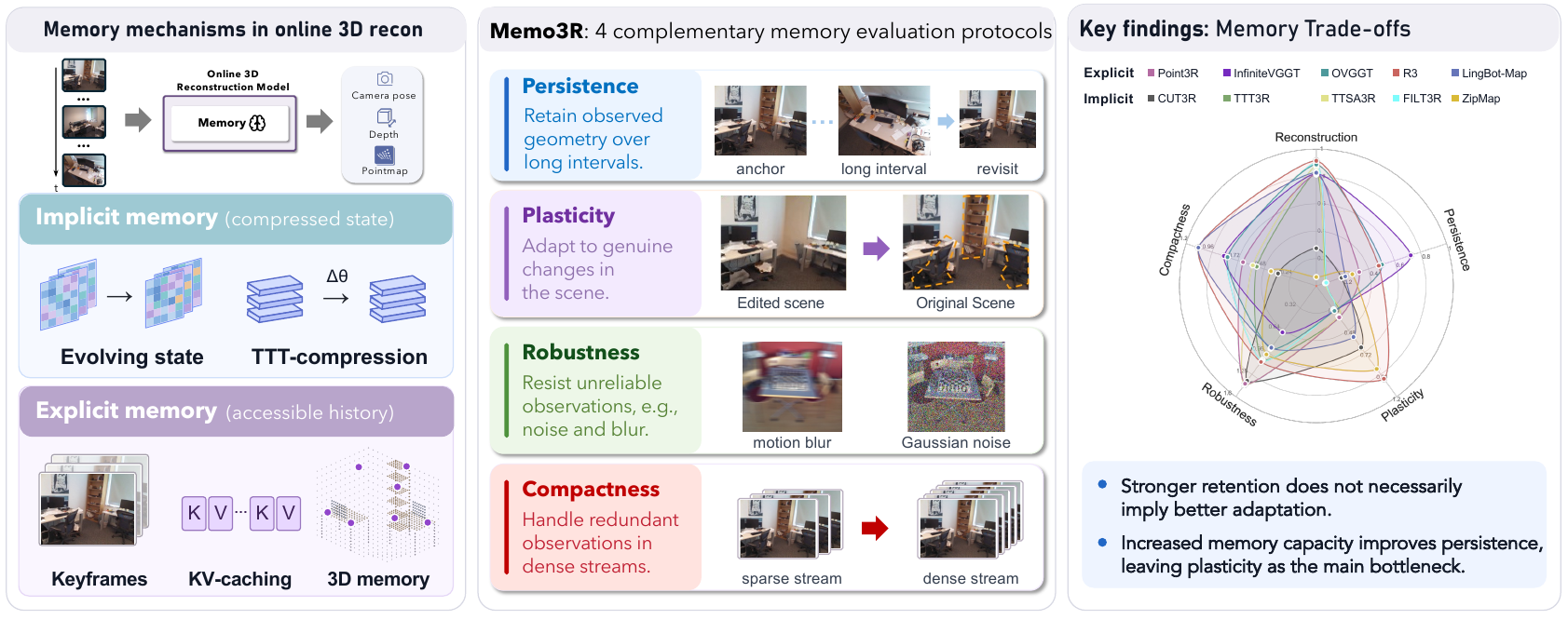}
    \captionsetup{hypcap=false}
    \captionof{figure}{%
\textbf{Overview of \Ours.} We introduce a memory-centric benchmark for online 3D reconstruction. \textbf{Left.} Representative implicit and explicit memory mechanisms. \textbf{Middle.} Corresponding diagnostic protocols under causal streaming. \textbf{Right.} Key findings reveal trade-offs between retention and adaptation, with larger memories not necessarily improving plasticity.
    }
    \label{fig:teaser}
\end{minipage}
\vspace{0.5cm}
}]

\begin{abstract}
    Feed-forward online 3D reconstruction relies on memory to maintain scene information over long observation streams. However, existing benchmarks primarily measure reconstruction accuracy, offering limited insight into how memory retains history, adapts to scene changes, resists unreliable observations, and handles redundant inputs. We introduce \Ours, a diagnostic benchmark evaluating four complementary memory capabilities: persistence, plasticity, robustness, and compactness. Through controlled protocols measuring within-method performance changes, we evaluate reconstruction methods with diverse memory mechanisms. Our results reveal trade-offs: explicit memories generally exhibit stronger long-term retention and corruption resistance, whereas compressed memories often adapt more readily to scene changes. Increasing memory capacity does not necessarily improve adaptation. \Ours~provides a reusable framework for diagnosing these trade-offs and guiding future memory design.
\end{abstract}

\section{Introduction}
\label{sec:intro}

Online 3D reconstruction incrementally estimates scene geometry and camera motion from a stream of images.
Unlike offline reconstruction, which can jointly reason over all input views, online reconstruction must maintain useful scene information as new observations arrive.
This requires retaining previously observed geometry over long intervals, adapting to genuine scene changes, and resisting corruption from unreliable observations.
It must also handle large numbers of overlapping views without unnecessary interference or unbounded memory growth.
These requirements make memory central to reliable long-horizon 3D reconstruction.

Recent large geometry models~\citep{wang2025vggt,wang2025cut3r,wang2026pi,wang2026vggtomega} have advanced feed-forward 3D reconstruction by jointly predicting camera parameters, depth maps, and point maps from visual observations.
While these models provide efficient alternatives to traditional optimization-based pipelines~\citep{schoenberger2016sfm}, extending them to online reconstruction requires mechanisms for maintaining and updating information from previous observations.
To address this challenge, recent methods employ diverse memory mechanisms, ranging from evolving latent states~\citep{wang2025cut3r,chen2026ttt3r,zheng2026ttsa3r,jin2026filt3r} and test-time-adapted parameters~\citep{jin2026zipmap,zhang2026loger} to explicit keyframes~\citep{xu2026r}, cached features~\citep{zhuo2025streamvggt,yushi2026stream3r,yuan2026infinitevggt,lu2026ovggt}, and spatial memories~\citep{wang2025spann3r,wu2025point3r,wang2026amb3r}.
Despite their architectural differences, these approaches share the goal of supporting geometric predictions using information accumulated from past observations. 
However, their diverse memory designs raise an important challenge: evaluating how effectively they retain and update scene information over time.

Existing 3D reconstruction benchmarks primarily evaluate task-level accuracy, including camera pose estimation~\citep{sturm2012benchmark,dai2017scannet,zhou2018stereo,reizenstein2021common}, video depth prediction~\citep{palazzolo2019refusion,geiger2013vision,bozic2021transformerfusion}, and point-map estimation~\citep{shotton20137scenes,azinovic2022nrgbd,yuan2026infinitevggt,zhang2026loger}. Such metrics reveal whether a reconstruction is accurate, but provide limited insight into why an online model succeeds or fails as a memory system.
For example, poor reconstruction after a long sequence may result from forgetting previously observed geometry, incorporating unreliable observations, or failing to adapt to genuine scene changes. 
Conversely, strong reconstruction accuracy does not necessarily imply that a model can retain historical information over long intervals or efficiently handle redundant observations. 
Moreover, evaluation practices such as chunk-wise processing, post-hoc refinement, or state resets can obscure memory behaviour by allowing additional optimization or shortening the effective retention horizon.

Crucially, effective memory is not a single capability.
A memory that preserves historical geometry over long intervals may also retain outdated information after the scene changes. 
Conversely, a memory that readily incorporates new observations may overwrite useful history or become vulnerable to corrupted inputs. 
Similarly, efficiently handling highly redundant observations does not necessarily imply strong long-term retention. 
These tensions suggest that memory mechanisms should be evaluated along complementary dimensions, rather than solely through their final reconstruction accuracy. Although related memory capabilities have been studied in memory-augmented neural networks~\citep{weston2014memory,graves2014neural,graves2016hybrid}, continual learning~\citep{kirkpatrick2017overcoming,delange2021continual}, object permanence~\citep{shamsian2020learning,tokmakov2021learning,plizzari2025spatial,patraucean2023perception}, and long-horizon reasoning~\citep{grauman2022ego4d,khanna2024goat,hu20253dllmmem}, online 3D reconstruction presents distinct requirements for maintaining metric geometry, camera context, and spatial consistency over causal observation streams.

In this paper, we introduce \Ours, a diagnostic benchmark that studies online 3D reconstruction through the lens of memory. Rather than treating memory as an implementation detail, \Ours~ characterizes four complementary capabilities, illustrated in \Cref{fig:teaser}: \textbf{(i) persistence}, retaining previously observed scene information over long intervals; \textbf{(ii) plasticity}, incorporating genuine scene changes while preserving unaffected geometry; \textbf{(iii) robustness}, resisting unreliable observations that could corrupt accumulated scene information; and \textbf{(iv) compactness}, effectively handling redundant observations in dense image streams without degrading reconstruction quality. For each dimension, we introduce a controlled diagnostic protocol that probes the corresponding memory capability through within-method changes in reconstruction performance. By reorganizing existing reconstruction datasets into targeted evaluation sequences, \Ours~enables systematic assessment of diverse memory mechanisms without relying on direct comparisons of absolute reconstruction accuracy.

Our evaluation reveals memory-specific trade-offs that conventional reconstruction metrics obscure. In particular, stronger long-term retention and corruption resistance do not necessarily translate into better adaptation to scene changes. Moreover, increasing memory capacity improves retention but does not consistently improve adaptation. These findings highlight the need for memory mechanisms that balance retaining historical information with selectively incorporating new evidence. To support future research, we will release the benchmark code, evaluation data, and evaluated models, enabling reproducible comparisons and systematic evaluation of new memory mechanisms.

\section{Related Work}

{We focus here on feed-forward online 3D reconstruction and their memory mechanisms.} Additional background on general reconstruction pipelines and offline methods are discussed in Supp. \cref{sec:supp_related_works}.

\noindent\textbf{Memory in Online 3D Reconstruction.} Recent online feed-forward reconstruction methods use diverse mechanisms to retain historical scene information. These include implicit memories based on evolving latent states~\citep{wang2025cut3r,chen2026ttt3r,zheng2026ttsa3r,jin2026filt3r} or test-time-adapted parameters~\citep{jin2026zipmap,zhang2026loger}, and explicit memories based on keyframes~\citep{xu2026r}, KV caching~\citep{yuan2026infinitevggt,lu2026ovggt}, or spatial representations~\citep{wang2025spann3r,wu2025point3r,wang2026amb3r}. Although these mechanisms share the goal of supporting reconstruction from historical observations, their retention, adaptation, robustness, and redundancy-handling behaviours remain insufficiently characterised.

\noindent\textbf{Memory-centric Benchmarking}. 
Memory-centric benchmarks evaluate whether models can retain, retrieve, and update information over long contexts. 
Prior work has studied such capabilities in long-horizon reasoning~\citep{zhang2025vlabench,goletto2024amego}, continual learning~\citep{delange2021continual,tang2024vilco}, embodied perception~\citep{hu20253dllmmem,yang2025thinking} and object permanence~\citep{shamsian2020learning,tokmakov2021learning,plizzari2025spatial,patraucean2023perception}. 
For example, 3DLLM-Mem~\citep{hu20253dllmmem} evaluates long-term spatial-temporal memory for embodied 3D reasoning, while ViLCo-Bench~\citep{tang2024vilco} studies episodic memory in continual video-language tasks. 
In contrast, online 3D reconstruction requires memory to preserve metric geometry, camera context, and spatial consistency under causal streaming. 
Existing reconstruction evaluations mainly measure final output quality and provide limited diagnostic insight into how memory retains, updates, resists corruption, or compresses scene history. 
\Ours{} addresses this gap by introducing memory-targeted diagnostic protocols for feed-forward online 3D reconstruction.

\section{Benchmarking Setup}
\label{sec:setup}
This section defines the common causal evaluation setting used throughout \Ours. We first formulate online reconstruction with memory, then categorize the memory implementations evaluated in our benchmark, and finally describe the datasets, metrics, and model selection criteria.

\noindent\textbf{Formulation}. 
Given an image stream $\mathcal{I}_{1:T}=\{I_1,\ldots,I_T\}$, online 3D reconstruction aims to causally estimate scene geometry and camera trajectory as observations arrive. 
At each time step $t$, the model receives the current image $I_t$ together with a memory state $\mathcal{M}_{t-1}$ that summarizes previous observations. 
It then predicts camera parameters $\hat{\Pi}_t$, a depth map $\hat{D}_t$, and a point map $\hat{P}_t$, while updating its memory:
\begin{equation}
    (\hat{Y}_t, \mathcal{M}_t)=g_\theta(I_t,\mathcal{M}_{t-1}),
    \label{eq:stream}
\end{equation}
where $\hat{Y}_t = \{\hat{\Pi}_t, \hat{D}_t, \hat{P}_t\}$ denotes the predicted 3D scene representation at time $t$, and $g_\theta$ is the streaming 3D reconstruction model parameterized by $\theta$. 
The memory state $\mathcal{M}_t$ abstracts any information carried forward from previous observations, regardless of its implementation. 
It may correspond to explicit spatial structures, cached tokens, latent hidden states, or adapted model parameters. 

{\noindent\textbf{Memory Types}.} We group existing methods into two broad categories according to how they represent historical information: explicit and implicit memory.

{\textit{Explicit Memory Methods}} retain historical observations or features as individually accessible entries. These include \textit{keyframe-based methods}~\citep{xu2026r}, which store selected past frames and their associated features; \textit{KV caching methods}~\citep{yushi2026stream3r,zhuo2025streamvggt,yuan2026infinitevggt,lu2026ovggt}, which cache keys and values from previous image tokens for subsequent attention; and \textit{3D memory methods}~\citep{wu2025point3r,chen2025long3r,li2026stac,wang2025spann3r}, which organize historical information in spatial structures, such as voxels or spatial pointers. These representations support direct retrieval of historical visual or geometric context, but require selection, fusion, pruning, or eviction strategies to reduce redundancy and control memory growth.

{\textit{Implicit Memory Methods}} compress historical information into a persistent latent state or model parameters. \textit{Evolving state methods}~\citep{wang2025cut3r,chen2026ttt3r,zheng2026ttsa3r,jin2026filt3r} retrieve and update a latent state as new observations arrive, while \textit{test-time training compression methods}~\citep{jin2026zipmap} encode sequence-specific information in a small set of fast weights updated online. Both approaches provide compact memory representations that naturally support causal processing, although individual historical observations are no longer directly accessible.

\noindent\textbf{Evaluated Methods.} 
We evaluate representative methods with publicly available implementations across two memory categories.
\textit{Implicit memories} include evolving-state methods CUT3R~\citep{wang2025cut3r}, TTT3R~\citep{chen2026ttt3r}, TTSA3R~\citep{zheng2026ttsa3r}, and FILT3R~\citep{jin2026filt3r}, and online version of ZipMap~\citep{jin2026zipmap} with TTT compression. \textit{Explicit memories} include Point3R~\citep{wu2025point3r} with pointer-based 3D memory, InfiniteVGGT~\citep{yuan2026infinitevggt} and OVGGT~\citep{lu2026ovggt} with KV caching, and $\text{R}^3$~\citep{xu2026r} and LingBot-Map~\citep{chen2026lingbot} with keyframe-based memory. Memory components are detailed in Supp. Tab. A1. All methods are evaluated under a strictly causal online protocol without chunk-wise processing, state resets, or post-processing.

\noindent\textbf{Evaluation Principle.}
Rather than ranking reconstruction models by absolute accuracy, \Ours{} evaluates how their performance changes under controlled memory challenges.
Since the evaluated methods differ in their backbones, training datasets, optimization strategies, and memory implementations, differences in absolute reconstruction accuracy cannot be attributed solely to memory mechanisms.
We use publicly available pretrained models rather than retraining under uniform conditions, which would not eliminate architectural differences and could alter their intended memory behaviour.
We therefore focus on within-method performance changes under controlled interventions, including increasing retention intervals, introducing scene changes or observation corruptions, and varying input redundancy.
Although this approach does not fully disentangle the effects of training and architecture, it enables systematic diagnosis of memory behaviour across diverse reconstruction systems.

{\noindent\textbf{Datasets}.} Following prior work~\citep{chen2026ttt3r,xie2026scal3r,jin2026filt3r}, {we build our benchmark on three 3D reconstruction datasets}: 7-Scenes~\citep{shotton20137scenes} for static indoor scenes with varied camera trajectories; Bonn~\citep{palazzolo2019refusion} for dynamic indoor scenes; and Virtual KITTI 2 (VKITTI2)~\citep{cabon2020vkitti2} for large-scale dynamic outdoor scenes with forward-driving motion.
We sample up to 1000 frames from each sequence using a stride of 1.

{\noindent\textbf{Base Metrics}}. Following previous work~\citep{wang2025cut3r,chen2026ttt3r,jin2026filt3r}, we use Chamfer Distance (CD) as the metric for geometric accuracy. CD is computed as the average of accuracy and completeness: accuracy is the nearest-neighbor Euclidean distance from each reconstructed point to the ground truth, while completeness is computed in the reverse direction.

Although our main experiments use 3D reconstruction datasets, \Ours~is designed to be dataset- and representation-agnostic. Its diagnostic protocols operate on causal image streams and can be applied to other datasets and outputs, such as depth maps and camera trajectories, whenever suitable ground truth or evaluation metrics are available.

\section{\Ours: A Memory-centric Diagnostic Benchmark}

\Ours~evaluates memory for feed-forward online 3D reconstruction along four axes: persistence, plasticity, robustness, and compactness. 
Each diagnostic is designed to isolate one memory capability under a strictly causal protocol. 

\subsection{Persistence}
\label{sec:persistence}

Persistence measures the ability of an online reconstruction system to retain previously observed static scene content while continuing to process new frames.
Unlike short-term temporal smoothing, which only requires stability across adjacent frames, persistence requires memory to preserve geometry, scale, and pose context over long intervals, even after the corresponding region has left the current field of view.
We evaluate this property with a temporal retention test.

\noindent\textbf{Objective}.
The test measures whether accumulated memory continues to support accurate reconstruction of an anchor frame after the model has processed later observations.
A persistent memory should allow the model to reconstruct the geometry visible in the anchor frame with similar quality even as the retention interval increases; degradation indicates that subsequent observations have reduced the model's ability to reconstruct the historical scene.

\begin{figure*}[!t]
        \centering
    \includegraphics[width=\linewidth]{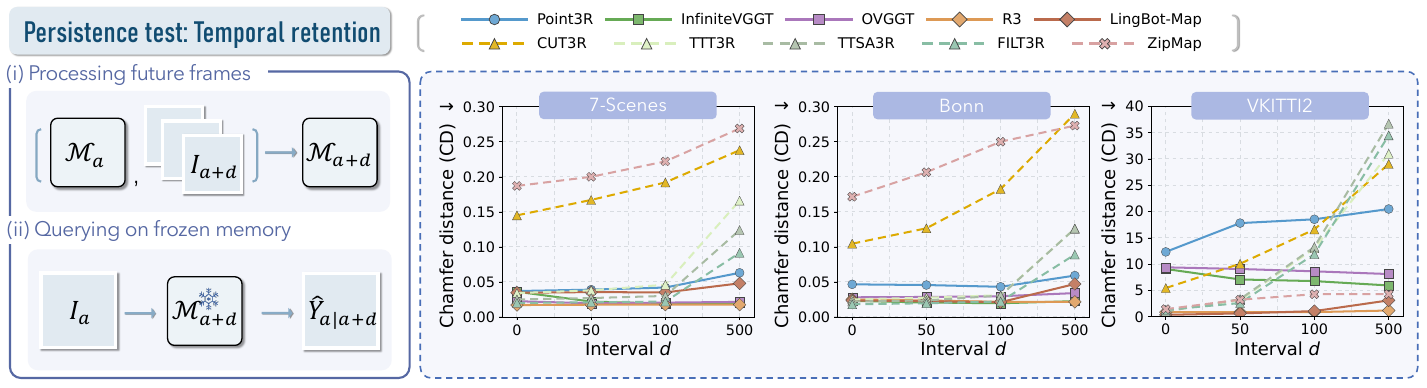}
    \vspace{-20px}
    \caption{Left: workflow of persistence test. The memory state $\mathcal{M}_{a}$ at anchor frame $I_a$ is updated with future frames, yielding $\mathcal{M}_{a+d}$. $\mathcal{M}_{a+d}$ is then frozen and queried using anchor frame $I_a$ to evaluate whether anchor-frame information is retained over interval $d$.  Right: persistence results. 
    }
    \label{fig:persist_results}
    \vspace{-10px}
\end{figure*}

\noindent\textbf{Protocol}.
Let $I_a$ denote an anchor frame, and let $R_a$ denote the visible scene region with available ground-truth geometry at time $a$.
As shown in \Cref{fig:persist_results} (left), we first run the model causally on the stream until time $a+d$, where $d$ is the retention interval.
We then freeze the resulting memory state, denoted by $\mathcal{M}^{*}_{a+d}$.
Finally, we query the model with the anchor image,
$\hat{Y}_{a|a+d} = g_\theta(I_a,\mathcal{M}^{*}_{a+d})$,
and evaluate the predicted geometry against the ground-truth point cloud of $R_a$.
Since the same anchor image is used across retention intervals, changes in reconstruction quality reflect how subsequent memory updates affect reconstruction of previously observed geometry.
The diagnostic query does not modify the frozen memory state.

\noindent\textbf{Key Variables}.
We vary $d \in \{0,50,100,500\}$ to measure how reconstruction quality changes as the model processes increasingly many frames after the anchor.
A persistent memory should produce stable depth maps, point maps, and camera estimates as $d$ increases, whereas a memory that forgets or is overwritten by later frames should show increasing reconstruction error.
We focus on changes relative to $d=0$, rather than directly comparing absolute reconstruction accuracy across methods.

\noindent\textbf{Results}.
\Cref{fig:persist_results} (right) reports the temporal retention curves on 7-Scenes, Bonn, and Virtual KITTI 2.
For each dataset, we evaluate on anchor frames shared across all intervals.
The absolute error reflects reconstruction quality on the anchor frames, while changes across retention intervals indicate sensitivity to subsequent memory updates.
Qualitative examples are provided in the supplementary material.

\noindent\underline{\textit{Implicit memories exhibit long-horizon degradation.}}
Across all three datasets, evolving-state methods exhibit increasing reconstruction error as the retention interval grows:
On 7-Scenes and Bonn, TTT3R, TTSA3R, and FILT3R maintain relatively low errors at $d \leq 100$, but degrade substantially at $d=500$.
On VKITTI2, their initial advantage over CUT3R disappears at $d=500$, suggesting that fixed-size compressed states remain vulnerable to long-horizon information loss.
ZipMap also degrades on all datasets, but its error on VKITTI2 rises sharply at shorter intervals before stabilizing after $d=100$. This difference may reflect the smoother trajectories and more regular geometry of outdoor driving scenes, which could produce less interference than the more varied indoor observations.

\noindent\underline{\textit{Explicit memories provide stronger temporal retention.}}
In contrast, the evaluated explicit-memory methods generally exhibit significantly more stable performance across different retention intervals.
These methods retain historical information in directly accessible entries: Point3R uses spatial pointers, InfiniteVGGT and OVGGT cache KV features, LingBot-Map and $\mathrm{R}^3$ retain keyframe-based memory.
Such representations allow selective memory updates based on spatial or semantic proximity, without necessarily rewriting a shared compressed state, and potentially reducing interference with previously stored information.
Interestingly, InfiniteVGGT, OVGGT and $\mathrm{R}^3$ even improve with longer retention intervals on 7-Scenes, Virtual KITTI 2 and Bonn respectively, suggesting that the selectively accumulated context can support more accurate reconstruction when querying previously observed regions.

\subsection{Plasticity}
\label{sec:plasticity}

Plasticity measures whether memory can adapt when the scene itself changes. 
It is complementary to persistence: a useful memory should retain stable geometry over long horizons, but it should not preserve outdated content once later observations provide consistent evidence of a scene change. 
In online 3D reconstruction, plasticity therefore requires selective updates: the memory should revise changed regions while preserving unchanged geometry, scale, and camera context.

\begin{figure*}[t]
        \centering
    \includegraphics[width=\linewidth]{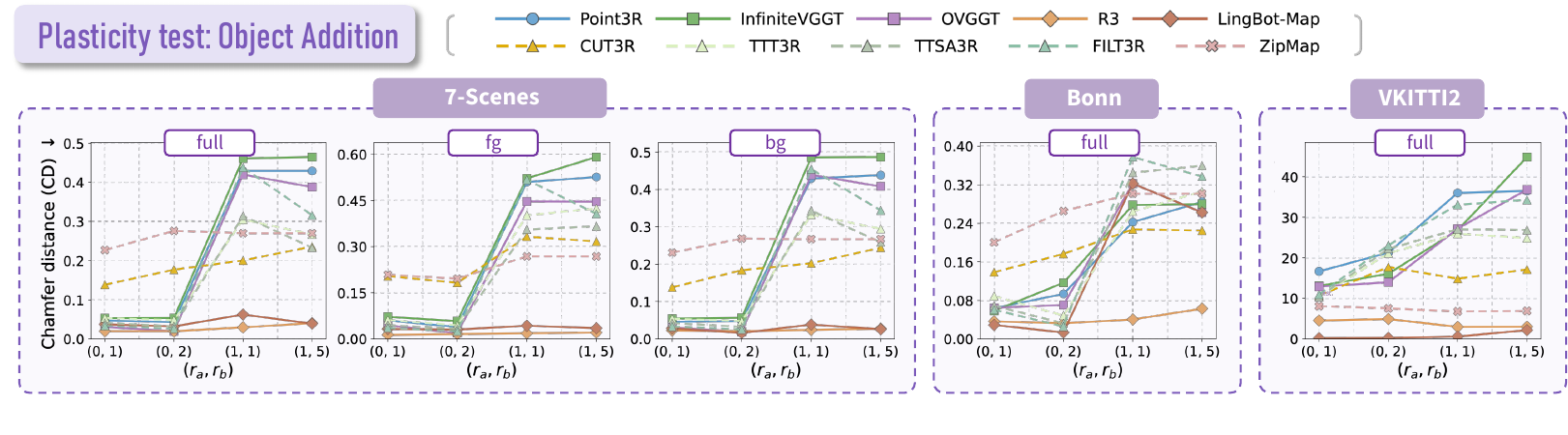}
    \vspace{-25px}
    \caption{Results of plasticity test under three datasets. fg: changed foreground. bg: unchanged background.}
    \label{fig:plastic_results}
    \vspace{-10px}
\end{figure*}

\noindent\textbf{Objective}. 
We evaluate plasticity with a controlled object-change test.
The goal is to measure whether a model can reconstruct changed geometry after prior exposure to an outdated scene state, while preserving the surrounding static scene.
This setting exposes two failure modes: overly rigid memories continue to reconstruct stale geometry, whereas overly plastic memories update too aggressively and corrupt unchanged regions.

\noindent\textbf{Protocol}. 
Given a clean sequence $\mathcal{I}$ in which an object $O$ is visible, we construct an edited sequence $\mathcal{I}^{-O}$ by removing $O$ and inpainting the exposed background, while leaving the rest of the image unchanged. 
We construct each evaluation stream in two stages. 
First, the model processes the edited sequence $\mathcal{I}^{-O}$ for $r_a$ repeated passes, which initializes or reinforces the memory with the edited scene state. 
Then, the model processes the original sequence $\mathcal{I}$ for $r_b$ repeated passes, which tests whether the memory can adapt to the changed scene.
Formally, the resulting stream is
\[
\mathcal{S}_{\mathcal{I}^{-O} \rightarrow \mathcal{I}, r} = ({\mathcal{I}^{-O}})^{r_a} \oplus \operatorname{rev}(\mathcal{I})^{r_b},
\]
where $\oplus$ denotes sequence concatenation, $\operatorname{rev}(\cdot)$ denotes sequence reversal, and $r=(r_a,r_b)$ specifies the number of repeated passes over the edited and original sequences.
{We reverse the original sequence so that the camera trajectory remains temporally continuous at the transition between $\mathcal{I}^{-O}$ and $\mathcal{I}$.}
The stream $\mathcal{S}_{\mathcal{I}^{-O}\rightarrow\mathcal{I},r}$ therefore evaluates object addition.
\Cref{fig:plastic} depicts the workflow of object-addition evaluation. 
{We evaluate predictions from the final round of the original sequence $\mathcal{I}$, ensuring that the evaluation frames are free of synthesis artifacts.} The detailed data generation procedure and quality analyses are provided in {Supp. \cref{sec:appendix_implementation}. We also provide additional object-removal evaluation in Supp. \cref{sec:additional_results}.}

The repeated-pass design tests two aspects of plasticity. 
Increasing $r_b$ measures whether memory can progressively incorporate valid post-change evidence over repeated observations. 
Increasing $r_a$ measures memory inertia, i.e., whether repeatedly reinforcing the pre-change scene makes the memory harder to update after the scene changes.
A pre-change-only setting provides a reference for reconstruction before valid post-change evidence is introduced.

\noindent\textbf{Metrics}. 
Given the object-changed region $R_O$ and the unchanged background region $R_B$, we report reconstruction quality on the last round of the original sequence, both for the full scene and separately for  $R_O$ and $R_B$. 
Errors in $R_O$ measure how accurately the model reconstructs changed geometry after prior exposure to the outdated scene, while error on $R_B$ measures collateral damage to unchanged scene content.
We also report adaptation curves over different rounds of original sequences.
The reduction of error in $R_O$ over post-change rounds characterizes adaptation speed, while the error on $R_B$ indicates whether the update remains spatially selective.
Comparing errors under different $r_a$ at fixed $r_b$ further characterizes memory inertia.

\noindent\textbf{Key Variables}. 
{We vary the number of repeated rounds $(r_a,r_b) \in \{(0,1),(0,2),(1,1),(1,5)\}$, which respectively evaluates (i) single-pass reconstruction performance on the original sequence without prior memory accumulation; (ii) two-pass reconstruction without a scene change, matching the total number of processed frames in $(1,1)$ to help distinguish sequence-length effects from adaptation to scene changes;} (iii) whether the memory can react to true scene changes after observing the edited sequence once;
(iv) update capacity: an effective plastic memory should reduce error in the changed region $R_O$ as $r_b$ increases, while maintaining stable reconstruction quality in the unchanged background $R_B$. 
Together, these variations diagnose whether memory can adapt to valid new evidence without globally disrupting stable scene content.

\noindent\textbf{Results}. \Cref{fig:plastic_results} shows the 3D reconstruction error in different repetition settings. An effectively plastic memory should exhibit only minor degradation from {$(0,2)$} to $(1,1)$, indicating that outdated information can be overwritten after the scene change, and should achieve better performance under $(1,5)$ as repeated observations of the changed scene provide stronger evidence for updating.

\noindent\underline{\textit{Compressed memories adapt more readily to genuine scene}} \noindent\underline{\textit{changes.}}
Overall, the evaluated compressed-memory methods, including evolving-state and TTT-compression approaches, exhibit stronger responsiveness to scene changes.
As $r_b$ increases, these methods more effectively incorporate the post-change observations, reducing residual errors in the changed region $R_O$ while better preserving reconstruction quality in the unchanged background $R_B$.
In contrast, explicit memories such as KV caching and 3D memory tend to preserve previously stored scene information more directly, which may improve persistence but also make outdated geometry harder to overwrite after genuine scene changes. $\mathrm{R}^3$ and LingBot-Map incur relatively small scene-change penalties on 7-Scenes.
$\mathrm{R}^3$'s selective keyframe management and confidence-weighted pose aggregation, and LingBot-Map's sliding window of recent features, may limit interference from outdated observations.

\noindent\underline{\textit{Selective state updates can limit plasticity.}}
We find that although TTT3R and TTSA3R improve persistence over CUT3R via more selective update strategies, they exhibit weaker plasticity than the original CUT3R model.
One possible reason is that evolving-state methods often use bounded update gates, which help suppress unreliable observations but may also limit the update magnitude when strong evidence of a genuine scene change appears.
This suggests a tension between filtering harmful updates and rapidly incorporating valid changes.
TTT-compression methods could in principle address this tension through adaptive test-time learning rates.
However, ZipMap only shows superior plasticity on VKITTI2, possibly due to its tuning data distribution and limited training sequence length.

Supp. \cref{sec:supp_memory_size} further shows the trade-off between persistence and plasticity: increasing explicit-memory capacity strengthens retention, while plasticity saturates or degrades, suggesting that effective adaptation can become a limiting factor even when memory capacity is abundant.

\subsection{Robustness}
\label{sec:robustness}

\begin{figure}[t]
    \centering
    \includegraphics[width=\columnwidth]{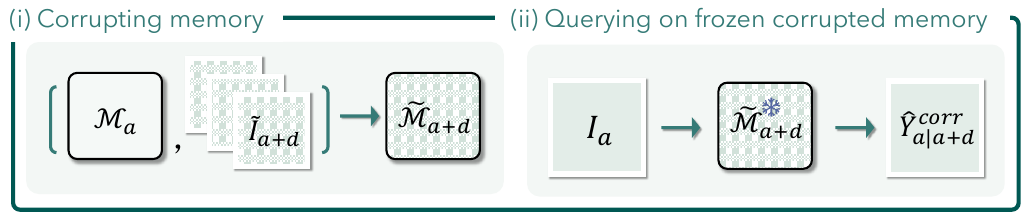}
    \vspace{-10px}
    \caption{Workflow of robustness test. Memory $\mathcal{M}_a$, constructed from clean frames through the anchor, is updated with corrupted future frames, then frozen and queried with the clean anchor to measure degradation.}
    \vspace{-10px}
    \label{fig:robustnesstest}
\end{figure}

\begin{figure*}[t]
        \centering
    \includegraphics[width=\linewidth]{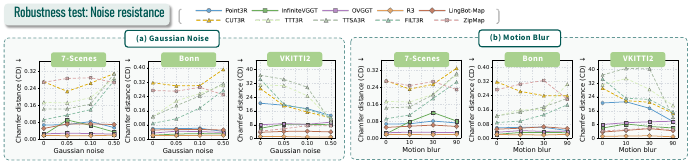}
        \vspace{-20px}
    \caption{Results of robustness test under increasing Gaussian noise and motion blur.}
    \vspace{-0px}
    \label{fig:robustness_results}
    \vspace{-5px}
\end{figure*}

Robustness measures whether memory remains stable when the input stream contains unreliable observations. Unlike plasticity, where later frames provide valid evidence of a scene change, corruptions should not substantially alter the stored scene representation. A robust memory should therefore preserve clean historical geometry while filtering, down-weighting, or otherwise resisting low-quality updates.

\noindent\textbf{Objective}. We test whether a memory initialized from clean observations can survive a later corrupted segment. The diagnostic asks how much previously stored geometry is lost when the model continues to update from frames affected by noise, blur, exposure shifts, or rolling-shutter artifacts.

\noindent\textbf{Protocol}. 
This protocol follows the temporal retention test in \Cref{sec:persistence}, but perturbs the frames processed after the anchor frame $I_a$, which are denoted as  $\tilde{\mathcal{I}}_{(a+1):(a+d)}$.
As illustrated in \Cref{fig:robustnesstest},
we first process clean frames up to the anchor time $a$ to obtain a clean memory state $\mathcal{M}_a$.
We then continue the stream with corrupted frames $\tilde{I}_{a+1},\ldots,\tilde{I}_{a+d}$ and obtain a corrupted memory $\tilde{\mathcal{M}}_{a+d}$.
After the corrupted segment, we freeze the memory and query the original clean anchor frame:
\[
    \hat{Y}^{\mathrm{corr}}_{a|a+d}
    =
    g_\theta(I_a,\tilde{\mathcal{M}}^{*}_{a+d}).
\]
As a clean-memory reference, {we also query the anchor frame using a memory state updated with the same $d$ future frames without corruption.}
\[
    \hat{Y}^{\mathrm{clean}}_{a|a+d}
    =
    g_\theta(I_a,\mathcal{M}^{*}_{a+d}).
\]
The difference between these two reconstructions measures how much the corrupted segment has damaged the memory of the anchor region.

\noindent\textbf{Metrics}.
We evaluate both $\hat{Y}^{\mathrm{clean}}_{a|a+d}$ and $\hat{Y}^{\mathrm{corr}}_{a|a+d}$ against the ground-truth geometry visible in the anchor frame. 
Let $E(\cdot)$ denote a reconstruction error metric such as Chamfer Distance.
A smaller gap between $E(\hat{Y}^{\mathrm{corr}}_{a})$ and $E(\hat{Y}^{\mathrm{clean}}_{a})$ indicates that useful historical information remains recoverable despite unreliable inputs, while a larger gap indicates that corrupted observations overwrite or degrade the stored memory. 

\noindent\textbf{Key Variables}. 
We vary the corruption type and severity. 
In our experiments, the corrupted interval length is fixed to 500 frames before revisiting the anchor frame. 
Additional implementation details are provided in Supp. \cref{sec:appendix_implementation}.

\noindent\textbf{Results}. 
\Cref{fig:robustness_results} reports the robustness results under Gaussian noise with increasing noise levels on the left, and motion blur with increasing blur severity on the right. {Additional results under lighting change are provided in Supp. \cref{sec:additional_results}.}

\noindent\textit{\uline{Explicit memories are more robust to corrupted observations.}} 
Explicit-memory methods generally show stronger robustness, particularly on the indoor datasets, which demonstrate that retaining accessible historical context can help preserve reconstruction quality despite corrupted inputs. Spatial 3D memory can limit interference through spatially localized updates, while KV-caching and keyframe methods employ selective update strategies to preserve informative cached context that remains useful even when later inputs are degraded.

\noindent\textit{\uline{Selective state updates reduce, but do not eliminate, corruption sensitivity.}} Among evolving state methods, TTT3R, TTSA3R and FILT3R generally improve over CUT3R, especially under mild and moderate corruptions, indicating that more selective {or adaptive} state update strategies can slow down the corruption process with lower updating weights. However, their performance still degrades under severe corruption. This is because each update in evolving state always modifies a compact global state. Once corrupted observations are absorbed into the state, the damage can affect reconstruction globally rather than being localized to specific memory entries. {On VKITTI2}, evolving-state methods perform better at the highest Gaussian noise level than under clean updates. One possible explanation is that severe corruption weakens subsequent updates, reducing interference with the stored anchor representation.

\subsection{Compactness}
\label{sec:compactness}
Compactness characterizes a memory's ability to handle redundant observations while preserving reconstruction-relevant information. 
Online image streams often contain substantial temporal redundancy, as consecutive frames repeatedly observe overlapping scene regions. 
An effective memory should exploit or filter this redundancy without allowing repeated updates to overwrite useful historical information or degrade reconstruction quality. 
We evaluate this capability through an information-density test, varying the temporal sampling stride to control the amount of redundant information processed by the model.

\begin{figure*}[!t]
        \centering
    \includegraphics[width=\linewidth]{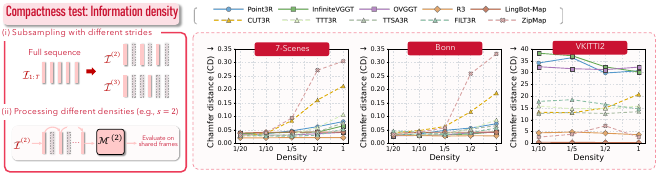}
    \vspace{-18px}
    \caption{Left: workflow of compactness test. We construct evaluation sequences with different information densities. Right: results of compactness tests with different information densities. 
    }
    \label{fig:compress_results}
    \vspace{-15px}
\end{figure*}

\noindent\textbf{Objective}. 
The information-density test measures how reconstruction quality responds to increasing observation redundancy. We construct streams of the same scene at different temporal sampling densities and evaluate reconstruction on a shared set of frames. As the stream becomes denser, the memory receives more overlapping observations but relatively less new information per frame. A memory that effectively handles redundancy should maintain or improve reconstruction accuracy, whereas degradation under denser observations indicates interference from unnecessary or poorly consolidated updates.
Rather than measuring storage size, which is often fixed or bounded by architectural design, this test evaluates whether memory remains effective as the amount of redundant input information increases.

\noindent\textbf{Protocol}. 
As shown in \Cref{fig:compress_results}~(left), given a full sequence $\mathcal{I}_{1:T}$ depicting a scene, we construct evaluation streams by subsampling the original sequence with different temporal strides: $\mathcal{I}^{(s)} = \{I_1, I_{1+s}, I_{1+2s}, \ldots\}$,
where $s$ denotes the sampling stride. 
Smaller strides produce denser streams with more overlapping observations and higher redundancy, while larger strides produce sparser streams with fewer observations and lower redundancy.

\noindent\textbf{Metrics}. {We evaluate reconstruction only on frames shared by all subsampled sequences within each dataset, and report reconstruction metric on the shared evaluation set.}

\noindent\textbf{Key Variables}. {We use $s\in\{1,2,5,10,20\}$ for 7-Scenes and Bonn, and $s\in\{1,2,5,10\}$ for VKITTI2.}
As $s$ decreases, the input stream becomes denser and contains more redundant observations. A compact memory should maintain reconstruction accuracy under these denser streams, indicating that it can absorb additional information without being overwhelmed by redundant observations.

\noindent\textbf{Results}.
\Cref{fig:compress_results} (right) reports the information-density curves. A compact memory should maintain reconstruction quality as input density increases, exhibiting a smaller increase in error with $1/s$.

\noindent\textit{\uline{Effective handling of redundant observations and long-term persistence are separate capabilities.}}
Although TTSA3R and FILT3R are less persistent than Point3R and InfiniteVGGT (\Cref{sec:persistence}), they maintain competitive performance under denser input streams. Conversely, $\mathrm{R}^3$ performs well in both diagnostics, potentially benefiting from selective keyframe retention as observation density increases. These findings suggest that handling redundant observations effectively does not necessarily imply strong long-horizon persistence.

Evolving-state and TTT-compression methods use fixed-size states or fast weights, which can lose historical details despite handling redundant inputs effectively. In contrast, 3D-memory and KV-caching methods preserve richer historical information but require mechanisms such as spatial fusion, pruning, or cache selection to manage redundancy. The stable performance of $\mathrm{R}^3$ and LingBot-Map under denser streams suggests that selective memory management can help maintain reconstruction quality.

\subsection{Lessons for Memory Design}
\label{sec:lessons}

Our diagnostic evaluations reveal several recurring patterns that suggest directions for designing more effective memory mechanisms in online 3D reconstruction.

\noindent\textbf{Retention alone is insufficient.}
The evaluated explicit-memory methods generally exhibit stronger long-term persistence, but often adapt less readily to genuine scene changes than compressed-memory approaches.
Moreover, our memory-budget analysis in Supp. \cref{sec:supp_memory_size} shows that increasing explicit-memory capacity improves persistence without consistently improving plasticity.
These findings suggest that retaining more historical information is not sufficient: future memory mechanisms should also support selective revision of outdated geometry while preserving unaffected scene information.

\noindent\textbf{Robustness and adaptation require different update behaviours.}
Selective state-update strategies can reduce sensitivity to corrupted observations, but may also limit responsiveness to genuine scene changes.
This tension highlights the importance of distinguishing unreliable observations from valid evidence that contradicts the current memory.
Future methods could investigate change-aware update mechanisms that suppress unreliable evidence while allowing stronger revisions when consistent observations indicate genuine scene changes.

\noindent\textbf{Redundancy handling and long-term retention are distinct.}
Our information-density test shows that some methods maintain reconstruction quality under dense, highly redundant observation streams despite exhibiting weaker long-horizon persistence.
This suggests that maintaining reconstruction quality under redundant observations does not necessarily imply effective long-term retention.
Future memory architectures should therefore consider redundancy management and long-term retention as separate design objectives.

Together, these findings suggest that future memory systems should balance multiple, potentially competing capabilities rather than optimizing retention or reconstruction accuracy alone.
\Ours~enables researchers to evaluate whether improvements in one memory capability introduce trade-offs in others, providing a systematic basis for developing memory mechanisms that retain, revise, and manage scene information over long observation streams.

\section{Conclusion}

We introduced \Ours, a diagnostic benchmark for evaluating memory in feed-forward online 3D reconstruction through persistence, plasticity, robustness, and compactness. Our controlled evaluations reveal distinct memory behaviours and trade-offs that conventional reconstruction accuracy does not capture. By making these behaviours measurable, \Ours~provides a reusable framework for diagnosing existing approaches and evaluating future memory mechanisms.

{
    \small
    \bibliographystyle{ieeenat_fullname}
    \bibliography{main}
}

\clearpage
\newpage

\clearpage
\appendix
\maketitlesupplementary

\setcounter{table}{0}
\renewcommand{\thetable}{A\arabic{table}}
\setcounter{figure}{0}
\renewcommand{\thefigure}{A\arabic{figure}}

\section{Limitations}
Memo3R focuses on feed-forward online reconstruction models with accessible implementations, and our main experiments use both indoor and outdoor RGB-D reconstruction datasets. 
{Although results on three datasets show similar trends, broader validation on embodied navigation settings remains future work. Our plasticity protocol relies on generated object-removal sequences and depth completion, which enables controlled scene changes but may introduce artifacts on changed areas. Finally, memory footprint is not perfectly comparable across heterogeneous implementations, therefore we report implementation-specific memory components alongside reconstruction quality.}

\section{Additional Related Works}
\label{sec:supp_related_works}

\noindent\textbf{Feed-forward 3D Reconstruction}. 
Traditional 3D reconstruction pipelines include Structure from Motion~\citep{agarwal2011building,kopf2021robust,pollefeys1999self,pollefeys2004visual,schoenberger2016sfm} and Multi-View Stereo~\citep{furukawa2015multi,schonberger2016pixelwise}.
In contrast, recent geometric foundation models~\citep{wang2024dust3r,leroy2024mast3r} enable feedforward 3D reconstruction from pairwise image input, directly predicting canonical 3D pointmaps. 
Follow-up works extend this paradigm to an arbitrary number of input views~\citep{wang2025vggt,wang2026pi,zhang2025flare,keetha2026mapanything}. However, the bidirectional-attention-based frameworks cause quadratic computation cost and memory consumption when the number of input frames increases. VGG-T$^3$~\citep{elflein2026vggt3} linearizes the complexity by replacing global attention layers~\citep{wang2025vggt} with MLP layers via test-time training. 
Despite these advances, the offline methods are not designed for incremental sequential input, motivating online reconstruction models that maintain memory across streams.

\noindent\textbf{Detailed Memory Categorizations}.

\noindent\textit{Evolving State Methods}~\citep{wang2025cut3r,chen2026ttt3r,zheng2026ttsa3r,jin2026filt3r} compress historical information into a persistent latent state. At each time step, the state is retrieved together with the current image and then updated to incorporate new observations. This memory is compact and naturally supports causal processing.

\noindent\textit{Test-time Training Compression Methods}~\citep{jin2026zipmap} store sequence-specific information in test-time-trainable layers. Instead of explicitly keeping past frames or geometric structures, the model updates a small set of fast weights online using the incoming observations, offering a highly compact memory representation.

\noindent\textit{KV Caching Methods}~\citep{yushi2026stream3r,zhuo2025streamvggt,yuan2026infinitevggt,lu2026ovggt} maintain a cache of keys and values computed from previous image tokens. Future frames can attend to cached tokens to retrieve historical visual context. This memory is directly accessible at the token level and can preserve detailed information, but its size grows with sequence length unless token pruning or eviction is applied.

\noindent\textit{Keyframe Methods}~\citep{xu2026r,chen2026lingbot} retain selected historical frames and their associated representations to support future predictions. This memory mechanism resembles KV caching but operates at frame-level granularity, with memory updates and eviction performed on entire keyframes.

\noindent\textit{3D Memory Methods}~\citep{wu2025point3r,chen2025long3r,li2026stac,wang2025spann3r} store historical information in explicit spatial structures, such as voxels or spatial pointers. These memories are geometrically interpretable and can be queried or updated according to spatial proximity, thereby effectively preserving scene structure, but require effective fusion, merging, and pruning strategies to avoid redundancy and control memory growth.

\section{Effect of Memory Size on Persistence-Plasticity Trade-off}
\label{sec:supp_memory_size}

\begin{figure*}[t]
  \centering

  \begin{minipage}[c]{0.24\textwidth}
    \centering
    \scriptsize
    \setlength{\tabcolsep}{3pt}
    \renewcommand{\arraystretch}{1.0}
    \begin{tabular}{@{}lr@{}}
      \toprule
      \textbf{Method} & \textbf{Memory (MiB)} \\
      \midrule
      CUT3R        & 3.75 \\
      TTT3R        & 436.31 \\
      TTSA3R       & 441.56 \\
      FILT3R       & 12.75 \\
      ZipMap       & 576.47 \\
      \midrule
      Point3R      & 8.15 \\
      InfiniteVGGT & 7031.2 \\
      OVGGT        & 1171.9 \\
      R$^3$        & 9875.8 \\
      LingBot-Map  & 10988.5 \\
      \bottomrule
    \end{tabular}
  \end{minipage}\hfill
  \begin{minipage}[c]{0.74\textwidth}
    \centering
    \includegraphics[width=\linewidth]{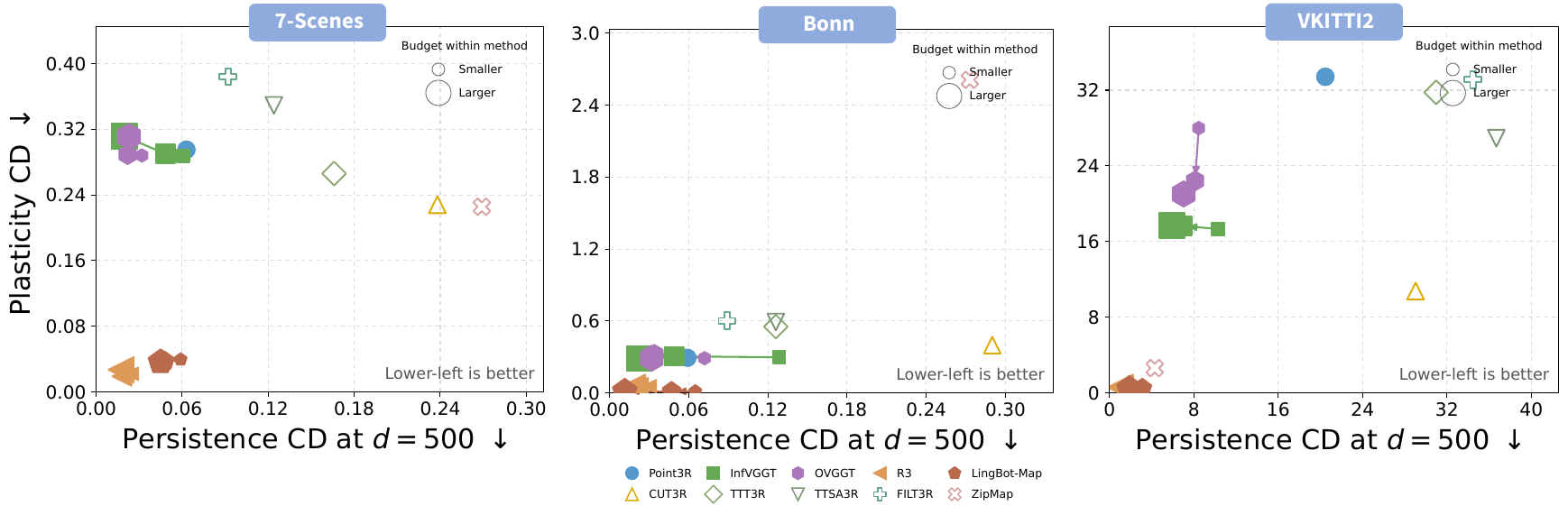}
  \end{minipage}

  \caption{Left: Memory size in MiB.
  Right: Persistence--plasticity trade-off under varying memory budgets.}
  \label{fig:memory_comparison}
\end{figure*}

In this section, we investigate how memory size shapes memory characteristics. Since equal byte counts do not imply equal representational capacity across heterogeneous memory forms, a strictly equal-budget comparison across all methods is not directly achievable. Instead, we vary the memory budget in explicit-memory methods, as they are directly accessible, and obtain results of persistence and plasticity tests under different memory sizes. For a fair comparison between two tests, regarding plasticity test, we sample original sequences to match the length of the evaluated sequences in the persistence test, then prepend their edited counterparts to construct the plasticity test streams. This ensures that the evaluations of two tests are on the same frames.

\noindent\textit{Memory Components}. In \Cref{tab:mem_components}, we list the memory components of each method used to calculate the memory-specific sizes shown in \Cref{fig:memory_comparison} (Left).

\begin{table}[!t]
    \centering
    \caption{Memory components retained during inference,
    including buffers used for memory updates.}
    \label{tab:mem_components}
    \footnotesize
    \setlength{\tabcolsep}{0.5em}
    \renewcommand{\arraystretch}{1.12}
    \begin{tabular*}{\columnwidth}{@{\extracolsep{\fill}}l|p{0.68\columnwidth}}
        \toprule
        Method & Memory components \\
        \midrule
        CUT3R
        & Persistent state, pose memory \\
        TTT3R
        & Persistent state, pose memory,
          cross-attention maps \\
        TTSA3R
        & Persistent state, pose memory,
          cross-attention maps, previous candidate state,
          previous image features \\
        FILT3R
        & Persistent state, pose memory,
          previous candidate state, per-token variance,
          drift-normalization EMA \\
        \midrule
        ZipMap
        & Scene-adapted fast weights in all TTT layers \\
        \midrule
        Point3R
        & Pointer positions and features, pose memory \\
        \midrule
        InfiniteVGGT
        & Backbone KV cache, camera-head KV cache,
          layer-wise cache-allocation statistics \\
        OVGGT
        & Backbone KV cache including protected anchors,
          camera-head KV cache, anchor-management state
          including anchor depth and pose for coverage-based
          selection \\
        \midrule
        LingBot-Map
        & Backbone KV caches for anchor frames,
          the local sliding window, and trajectory tokens,
          camera-head KV caches \\
        $\mathrm{R}^3$
        & Backbone KV cache, retained camera and relative-pose
          features, keyframe-selection features,
          reference poses, keyframe scores and metadata \\
        \bottomrule
    \end{tabular*}
\end{table}

\noindent\underline{\textit{Adaptation becomes the main bottleneck in larger memory.}} \Cref{fig:memory_comparison} (Right) compares persistence and plasticity on 7-Scenes, Bonn and VKITTI2 under varying memory budgets. Increasing the budget generally improves persistence, but plasticity generally saturates or even deteriorates as memory size increases. For example, on 7-scenes, plasticity CD increases from 0.288 to 0.311 for OVGGT and from 0.019 to 0.027 for $\mathrm{R}^3$, indicating worse adaptation. We hypothesize that larger memories retain more stale information, delaying adaptation to changed regions.  With abundant memory, effective adaptation therefore becomes a central challenge, consistent with observations in continual learning~\citep{cho2026forget}.

\noindent\textit{Persistence under different memory budgets.}
We further investigate how memory capacity influences persistence, examining whether the superior persistence of explicit memories stems from their larger memory budgets or the nature of their representations. To this end, we evaluate explicit-memory methods on the large-scale outdoor dataset VKITTI2 across multiple memory budgets, approximately matched to those of implicit-memory methods.

\begin{table*}[!t]
  \centering
  \caption{Persistence results at different memory sizes.
  Relative changes between intervals are shown alongside the absolute Chamfer Distance.}
  \label{tab:persistence_memory_size}
  \scriptsize
  \setlength{\tabcolsep}{0.6em}
  \begin{tabular}{llllll}
    \toprule
    Method & Memory size
    & $d=0$ & $d=50$ & $d=100$ & $d=500$ \\
    \midrule
    CUT3R
    & CUT3R
    & 5.457 & 10.068 ($-84.50\%$) & 16.596 ($-64.85\%$) & 29.028 ($-74.91\%$) \\
    Point3R
    & $\approx$ CUT3R
    & 12.328 & 17.795 ($-44.35\%$) & 18.518 ($-4.06\%$) & 20.475 ($-10.57\%$) \\
    Point3R
    & $\approx 2\times$ CUT3R
    & 11.942 & 13.973 ($-17.01\%$) & 14.931 ($-6.86\%$) & 15.447 ($-3.46\%$) \\
    Point3R
    & $\approx 4\times$ CUT3R
    & 11.324 & 13.061 ($-15.34\%$) & 13.435 ($-2.86\%$) & 17.203 ($-28.06\%$) \\
        FILT3R
    & $\approx 4\times$ CUT3R
    & 1.317 & 2.604 ($-97.72\%$) & 11.894 ($-356.76\%$) & 34.471 ($-189.82\%$) \\
    \midrule
    TTT3R
    & $\approx 100\times$ CUT3R
    & 1.174 & 3.139 ($-167.50\%$) & 13.003 ($-314.30\%$) & 30.980 ($-138.25\%$) \\
    TTSA3R
    & $\approx$ TTT3R
    & 1.000 & 3.344 ($-234.40\%$) & 13.270 ($-296.83\%$) & 36.684 ($-176.44\%$) \\
    ZipMap
    & $\approx 1.3\times$ TTT3R
    & 1.446 & 3.238 ($-123.89\%$) & 4.285 ($-32.33\%$) & 4.294 ($-0.20\%$) \\
    \midrule
    InfiniteVGGT
    & 80k $\approx$ TTT3R
    & 7.668 & 8.802 ($-14.79\%$) & 9.477 ($-7.67\%$) & 10.323 ($-8.93\%$) \\
    InfiniteVGGT
    & 640k $\approx 8\times$ TTT3R
    & 9.948 & 8.592 ($+13.63\%$) & 8.562 ($+0.34\%$) & 6.906 ($+19.35\%$) \\
    InfiniteVGGT
    & 1.2M $\approx 15\times$ TTT3R
    & 9.076 & 7.086 ($+21.93\%$) & 6.776 ($+4.37\%$) & 5.946 ($+12.25\%$) \\
    OVGGT
    & 200k $\approx 2.5\times$ TTT3R
    & 9.392 & 9.077 ($+3.35\%$) & 8.632 ($+4.91\%$) & 8.116 ($+5.98\%$) \\
    \midrule
        $\mathrm{R}^3$
    & $\approx 23\times$ TTT3R
    & 0.875 & 0.890 ($-1.71\%$) & 0.879 ($+1.24\%$) & 1.184 ($-34.70\%$) \\
    LingBot-Map
    & $\approx 25\times$ TTT3R
    & 0.363 & 0.634 ($-74.66\%$) & 1.072 ($-69.09\%$) & 3.110 ($-190.11\%$) \\
    \bottomrule
  \end{tabular}
\end{table*}

We show the results in \Cref{tab:persistence_memory_size}. With budgets of 640k and 1.2M tokens, InfiniteVGGT consistently improves as the retention interval $d$ increases, matching the trend observed on 7-Scenes. At the smallest budget of 80k tokens, however, its cache retains little context beyond the anchor frame, and reconstruction quality instead deteriorates with increasing $d$. This reversal suggests that InfiniteVGGT's ability to benefit from intervening observations depends on sufficient cache capacity. Nevertheless, both Point3R and InfiniteVGGT exhibit smaller relative increases in reconstruction error from $d=0$ to $d=500$ at their minimum evaluated budgets than the implicit-memory methods, including evolving-state and TTT-compression approaches. These results suggest that persistence depends on both memory capacity and memory design: explicit memories can provide stronger temporal retention even under constrained budgets, although this does not necessarily translate into lower absolute reconstruction error.

\section{More Implementation Details}
\label{sec:appendix_implementation}

We evaluate the proposed protocols on NVIDIA RTX A6000 GPUs. A single evaluation of persistence, plasticity, or robustness can take several hours on 4 GPUs, while the compactness test takes approximately 1 hour.

\noindent\textbf{Test score calculation.}
For the four diagnostic dimensions in \Cref{fig:teaser}, we compute relative scores from full-scene Chamfer Distance (CD) as $E_{\mathrm{ref}}/E_{\mathrm{test}}$, where higher values indicate better performance relative to the reference. We align the predicted geometry to the ground truth using Umeyama alignment~\cite{umeyama1991umeyama} following standard protocol~\cite{teed2021droid}.
For persistence, we use $d=0$ as the reference and $d=500$ as the test, and divide the resulting ratio by two for visualization.
For plasticity, we compare $(r_a,r_b)=(1,5)$ against the reference $(0,1)$, averaging the ratios across object removal and addition where available; VKITTI2 includes only object addition.
For robustness, we use the clean-sequence result as the reference and average the ratios for the strongest Gaussian noise ($n=0.50$) and motion blur ($m=90$).
For compactness, we use the sparse sequence $\mathcal{I}^{(10)}$ as the reference and the dense sequence $\mathcal{I}^{(1)}$ as the test.
We compute ratios before averaging over settings or directions within each dataset, then average the three dataset scores with equal weight.
Unchanged error corresponds to a score of $1$, or $0.5$ for persistence; improvements beyond these values are retained.

\noindent\textbf{Persistence test}. {The evaluation is implemented by selecting every frame that satisfies $a+d \leq T$ as the anchor frame. For fair comparison across different retention intervals, we evaluate all intervals on the shared valid anchor image range, defined by the largest retention interval. Since the maximum interval is $d=500$, we use the first 500 frames of each 1000-frame sequence as anchor frames}.

\begin{figure*}[t]
        \centering
    \includegraphics[width=\linewidth]{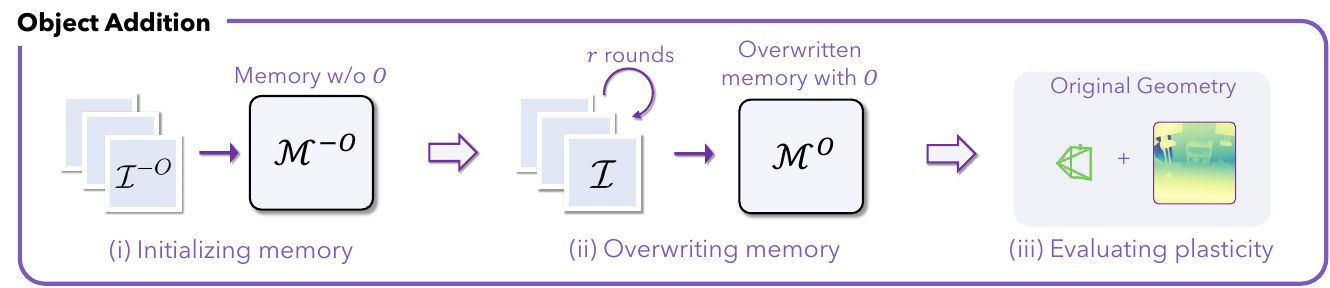}
    \vspace{-15px}
    \caption{Workflow of the plasticity test. The memory is initialized from the object-removed sequence $\mathcal{I}^{-O}$, then updated with the clean sequence $\mathcal{I}$ containing object $O$ for $r$ rounds. Final-round predictions are evaluated against the original scene geometry.}
    \label{fig:plastic}
    \vspace{-10px}
\end{figure*}

\noindent\textbf{Plasticity test}. For the indoor datasets 7-Scenes and Bonn, we synthesize images and geometry by removing objects, as detailed below together with our quality assessment procedure. For the outdoor dataset VKITTI2, reliable inpainting is more challenging: removing vehicles can expose large, previously occluded regions, while street geometry and depth variations make it difficult to maintain consistency between the synthesized appearance and geometry across frames. We therefore use the provided instance masks in VKITTI2 to select foreground objects across video frames and replace their image regions with black pixels, creating a proxy for post-change observations. Our results suggest that this masking-based setting also supports plasticity evaluation without requiring synthesizing and inpainting. This broadens the applicability of our protocol to datasets with ground-truth geometry and temporally consistent object masks.

\begin{figure*}[t]
        \centering
    \includegraphics[width=\linewidth]{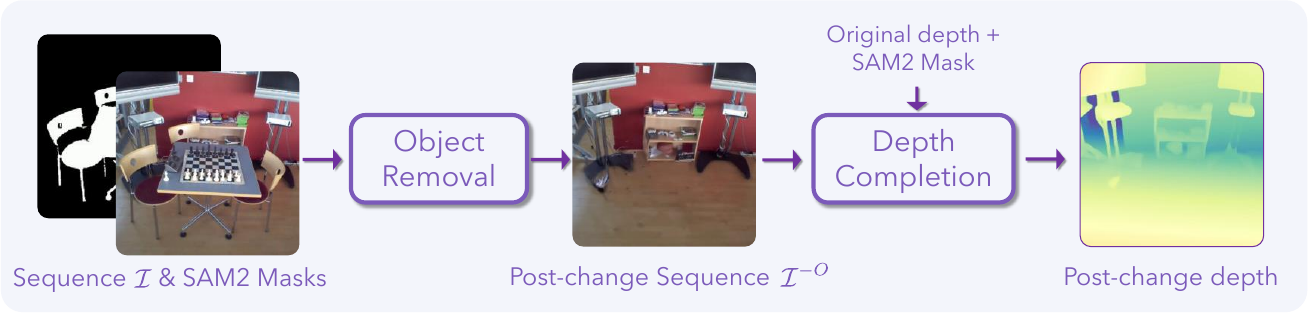}
    \caption{Workflow for generating the post-change geometry ground truth.}
    \label{fig:supp_plastic}
\end{figure*}

\noindent\textit{Data generation}. \Cref{fig:supp_plastic} illustrates the workflow for generating post-change geometry.  
For each video sequence, we first select and segment target foreground objects using SAM2~\citep{ravi2025sam2}. 
We then remove these objects using a video object-removal diffusion model~\citep{fu2026effecterase}. 
Finally, we apply a depth completion model~\citep{ke2026capa} to estimate depth in the inpainted regions, yielding post-change geometry for evaluation.

\begin{figure}[t]
        \centering
    \includegraphics[width=\linewidth]{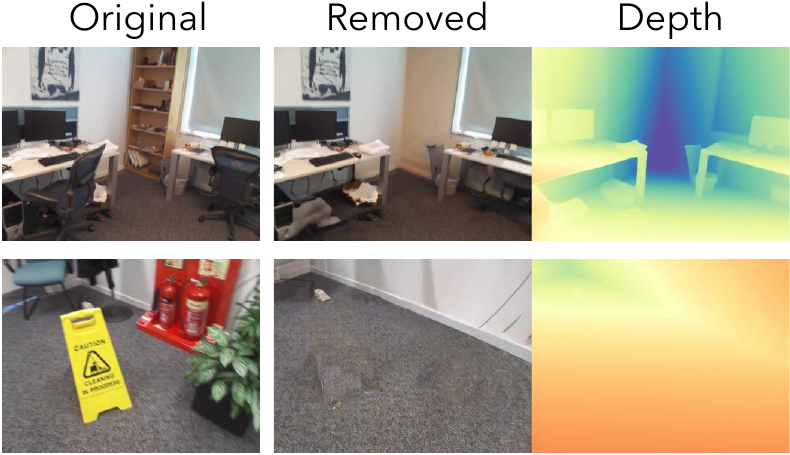}
    \caption{More examples of inpainted images and geometry.}
    \label{fig:supp_plastic_qual}
\end{figure}

\noindent\textit{Quality control and validation}. {To control data quality, we manually select prompt points for SAM2, visually verify the temporal and spatial consistency of resulting video object masks, and inspect the mask-based inpainting results to exclude samples with artifacts. We further assess depth-inpainting accuracy on the original 7Scenes dataset by masking ground-truth depth maps with the same SAM2 masks, recovering the masked depth with the same depth-inpainting model and comparing the predictions against the corresponding ground truth. The MAE and AbsRel results can be as low as 0.0095 and 0.0127, respectively. To constrain the influence of generated geometry on plasticity evaluation,  we propose two evaluation settings, in which the object-addition setting uses the original ground-truth depth as its evaluation target, same for the unchanged-background evaluation in the object-removal setting. Qualitative examples of the generated images and geometry are provided} in~\Cref{fig:supp_plastic_qual}.

\noindent\textbf{Robustness test}. We vary both the corruption type and level. As in \Cref{sec:robustness}, we consider three common image perturbations: Gaussian noise, motion blur and lighting change. For Gaussian noise, we perturb each input image by adding zero-mean i.i.d. noise to the normalized RGB values:
\[
\tilde{I} = \operatorname{clip}(I + \epsilon, 0, 1),
\qquad
\epsilon \sim \mathcal{N}(0, \sigma^2),
\]
where $\sigma \in \{0.05, 0.1, 0.5\}$ controls the noise level. For motion blur, we convolve each image with a linear motion-blur kernel. The kernel is initialized as a horizontal line, randomly rotated by an angle sampled uniformly from $[0^\circ, 180^\circ]$, and normalized to sum to one. We vary the kernel size over $\{10, 30, 90\}$, where larger kernels correspond to stronger blur. For lighting changes, we apply a global affine transformation to the normalized RGB values:
\[
\tilde{I} = \operatorname{clip}\bigl((1 + 0.35s)I + 0.05s,\, 0,\, 1\bigr)
\]
where $s \in \{-0.5, -1.0, -2.0\}$ controls the perturbation severity. The same transformation is applied uniformly across all pixels and RGB channels, with more negative values of $s$ producing stronger darkening effects.

\begin{figure*}[t]
        \centering
    \includegraphics[width=0.8\linewidth]{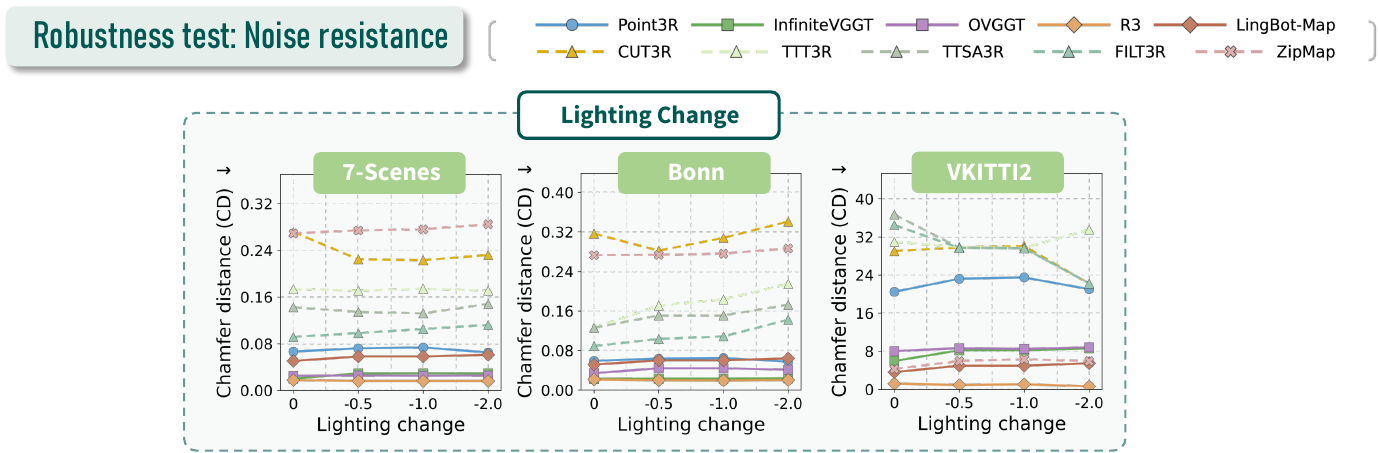}
    \caption{Results of robustness test under increasing lighting change.}
    \label{fig:supp_robustness_results}
\end{figure*}

\noindent\textit{Evaluation interval}. Because  repeatedly processing perturbed frames by selecting every frame as anchor frame can cause large computational cost, we set the interval of anchor frame as every five frames, and only evaluate reconstruction quality on the selected anchor frames.

\noindent\textbf{Method configurations}. We use the default settings from each method’s public implementation, with the $\mathrm{R}^3$-long checkpoint for $\mathrm{R}^3$. After initialization, all methods are configured for strictly online, frame-by-frame inference, and all memory components are frozen whenever required by our evaluation protocols. LingBot-Map requires an initial buffer of eight frames before sequential reconstruction begins. We retain this initialization and also evaluate the initialization frames, considering that its effect on the evaluation is limited relative to the full 1000-frame sequences.

\section{Additional Results}
\label{sec:additional_results}

We provide additional plasticity and robustness results.

\begin{figure*}[t]
        \centering
    \includegraphics[width=0.8\linewidth]{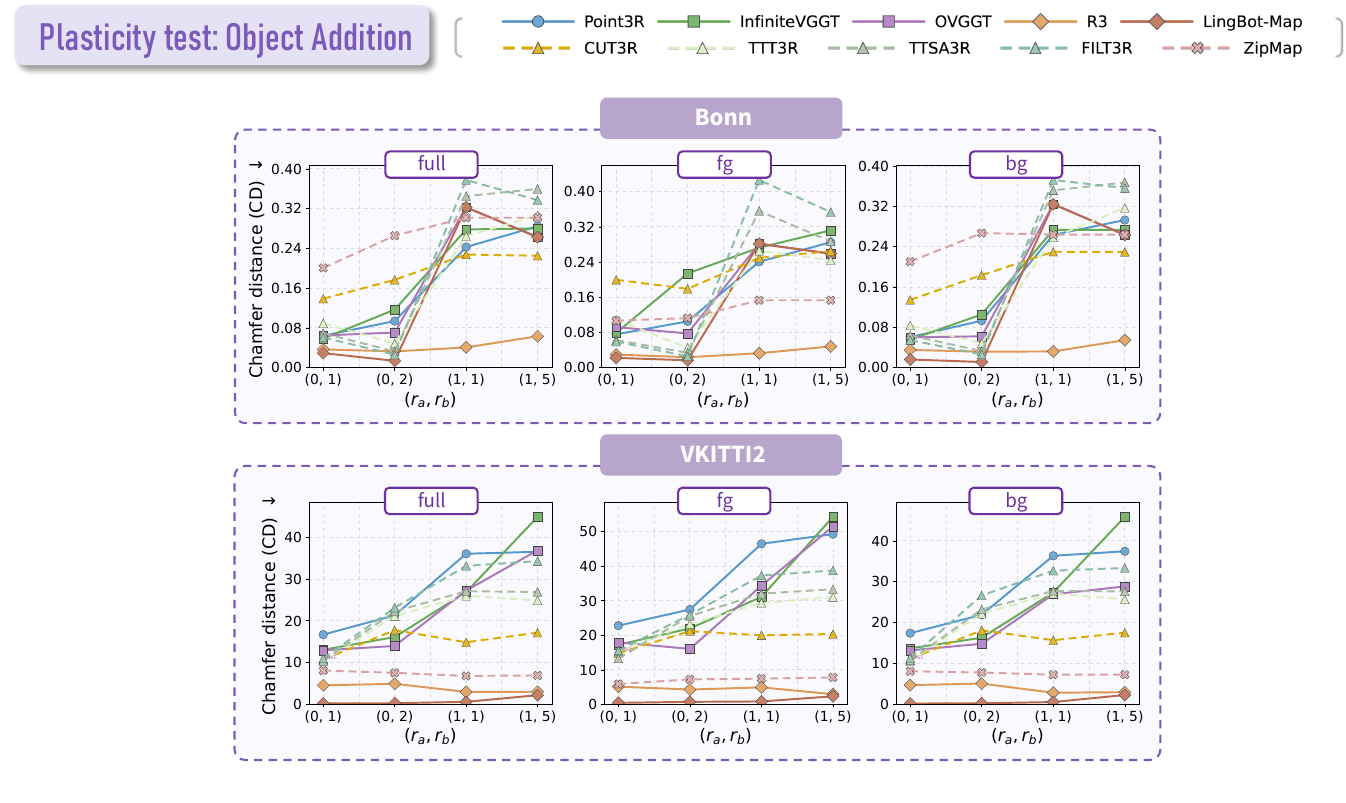}
    \vspace{-15px}
    \caption{Full results of object-addition plasticity test on Bonn and VKITTI2. fg: changed foreground. bg: unchanged background.}
    \label{fig:supp_plastic_add}

\end{figure*}

\begin{figure*}
        \centering
    \includegraphics[width=\linewidth]{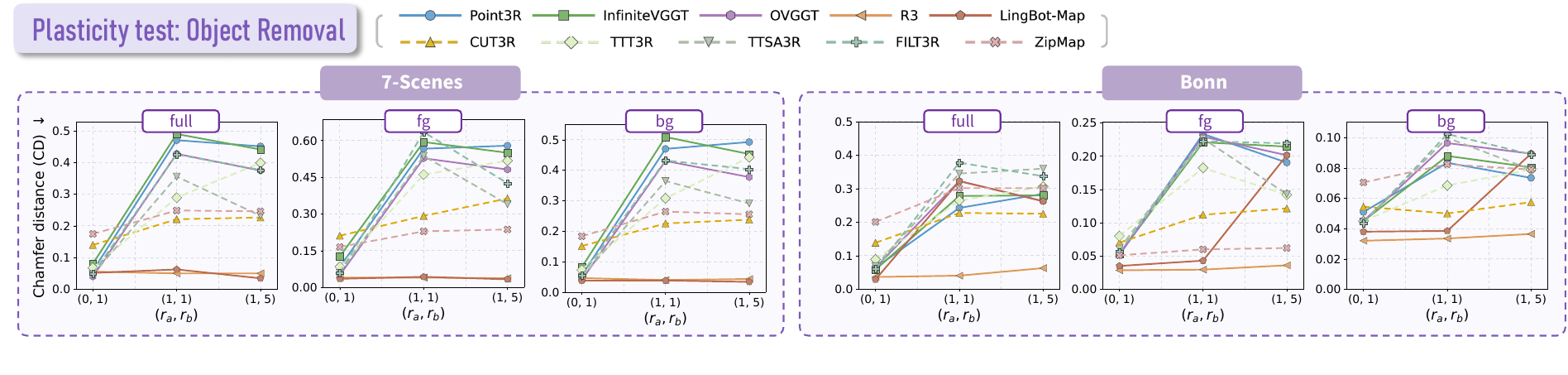}

    \caption{Results of plasticity test under 7-Scenes and Bonn on object removal. fg: changed foreground. bg: unchanged background.}
    \label{fig:plastic_results_remove}

\end{figure*}

\noindent\textbf{Plasticity tests.} In addition to the full 7-Scenes results in \Cref{sec:plasticity}, we present full object-addition results for Bonn and VKITTI2 in \Cref{fig:supp_plastic_add}. We also report object-removal results in \Cref{fig:plastic_results_remove}, evaluated against synthesized post-change geometry. These additional results support our findings in \Cref{sec:plasticity} that strong persistence does not necessarily imply strong plasticity: KV-caching and spatial-memory methods often exhibit substantial degradation after scene changes, and repeated post-change observations do not consistently restore reconstruction quality. However, strong results from $\mathrm{R}^3$ indicate that this trade-off depends on the memory design, potentially on memory update strategies, rather than applying uniformly to all explicit memories. For object removal setting, foreground evaluation uses inpainted depth as ground truth and may therefore be affected by synthesis artifacts, whereas background evaluation uses the original ground-truth geometry, avoiding uncertainty from synthesized evaluation targets.

\noindent\textbf{Robustness tests.} In addition to the Gaussian noise and motion blur results in \Cref{sec:robustness}, \Cref{fig:supp_robustness_results} presents results under lighting changes. The evaluated methods generally exhibit limited sensitivity to darkening, maintaining relatively stable reconstruction performance across the tested severity levels.

\section{Qualitative Results}

\begin{figure*}
    \centering
    \includegraphics[width=0.9\linewidth]{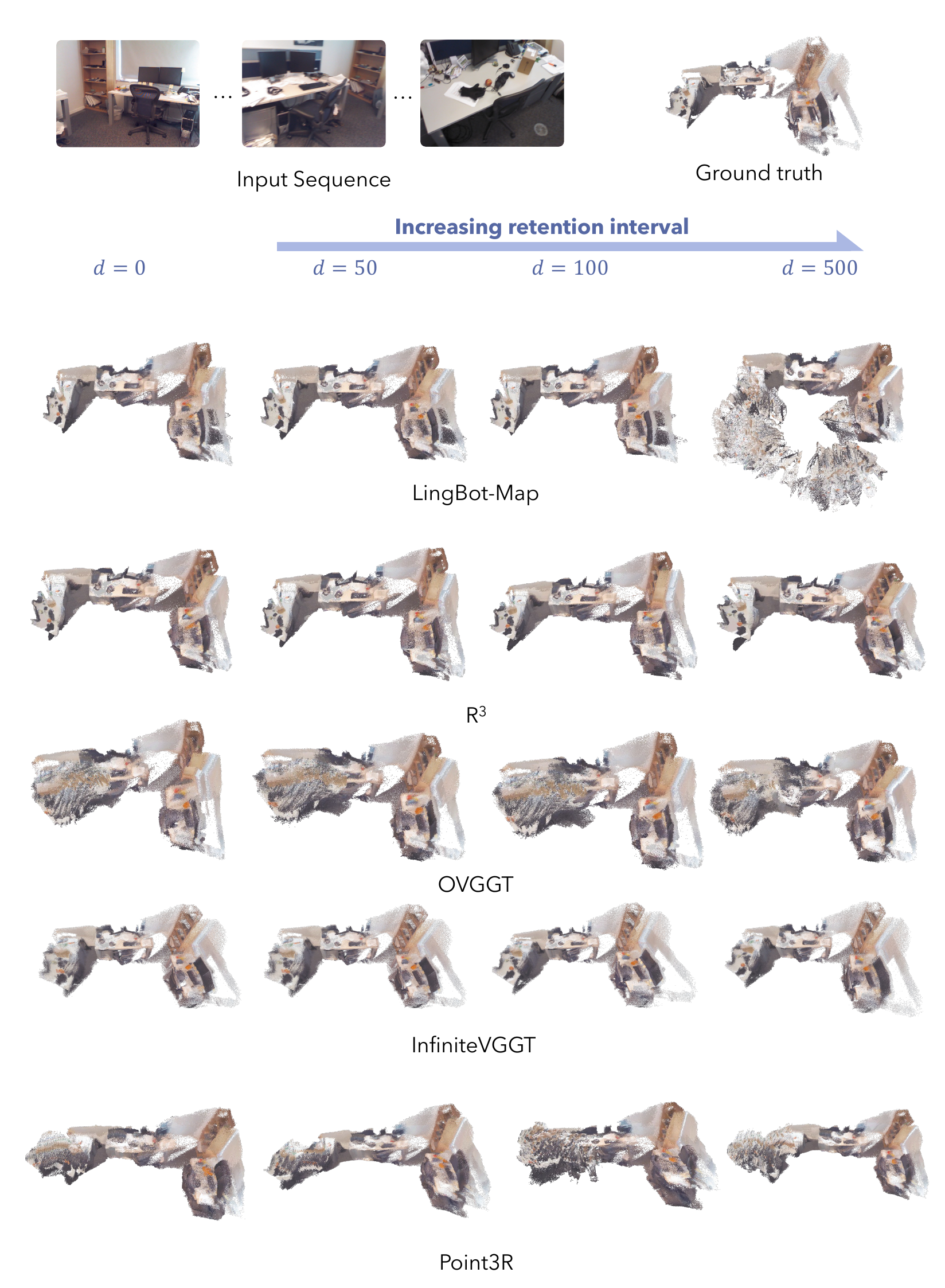}
    \caption{Qualitative examples of explicit-memory methods on 7-Scenes persistence test.}
    \label{fig:supp_qual}
\end{figure*}

\begin{figure*}
    \centering
    \includegraphics[width=0.8\linewidth]{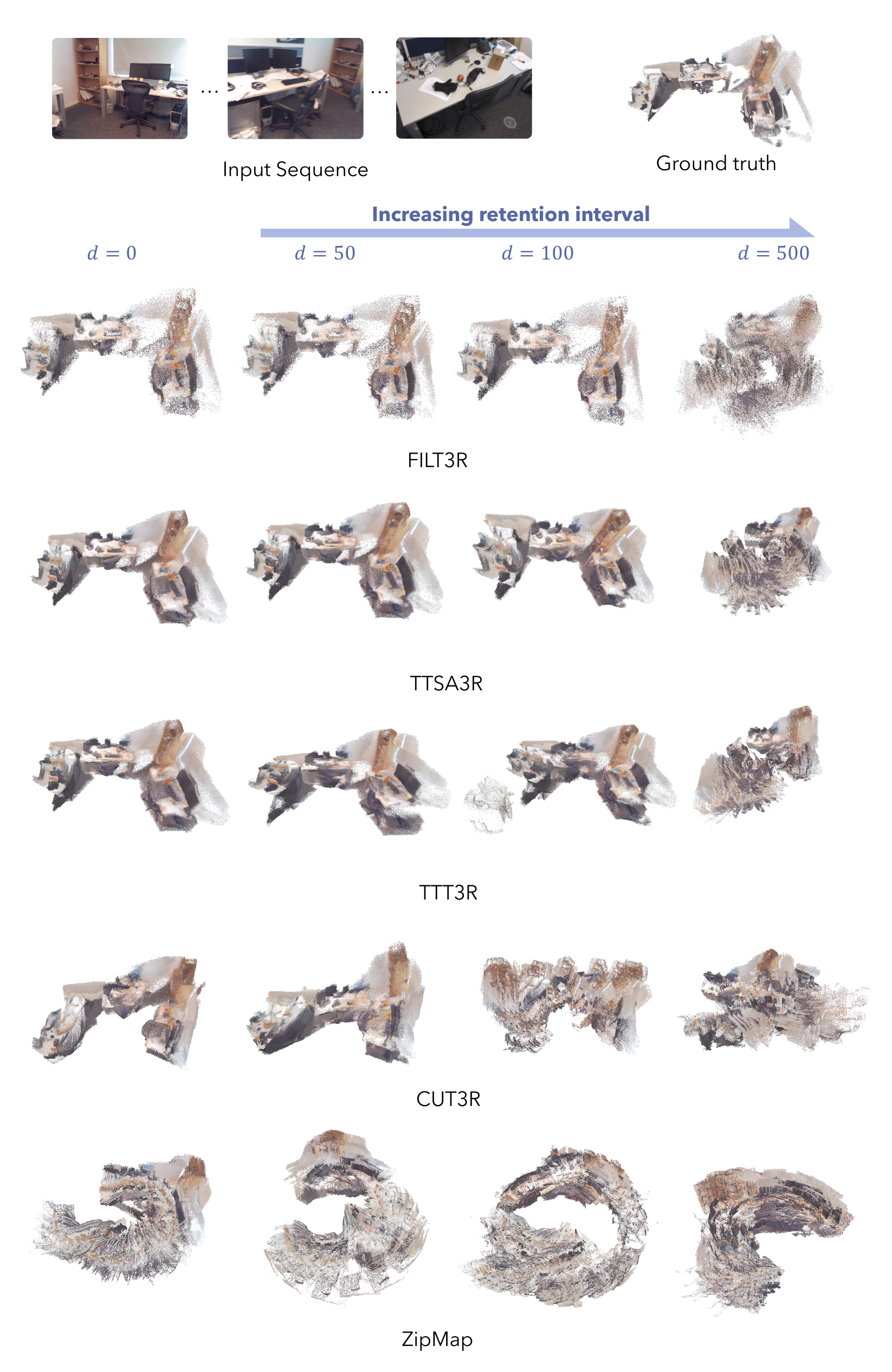}
    \caption{Qualitative examples of implicit-memory methods on 7-Scenes persistence test.}
    \label{fig:supp_qual_7scenes_imp}
\end{figure*}

\begin{figure*}
    \centering
    \includegraphics[width=0.9\linewidth]{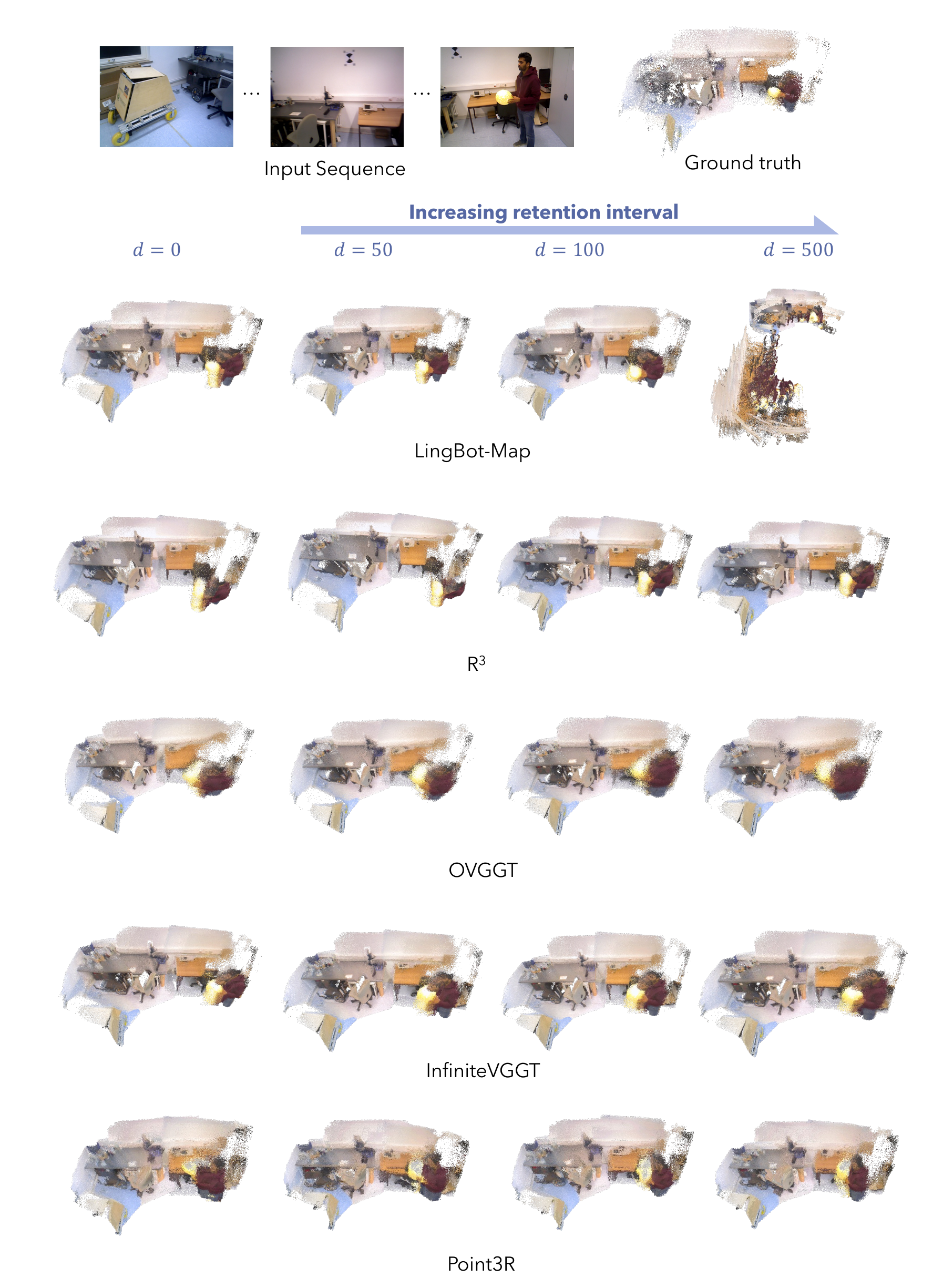}
    \caption{Qualitative examples of explicit-memory methods on Bonn persistence test.}
    \label{fig:supp_qual_bonn_exp}
\end{figure*}

\begin{figure*}
    \centering
    \includegraphics[width=0.9\linewidth]{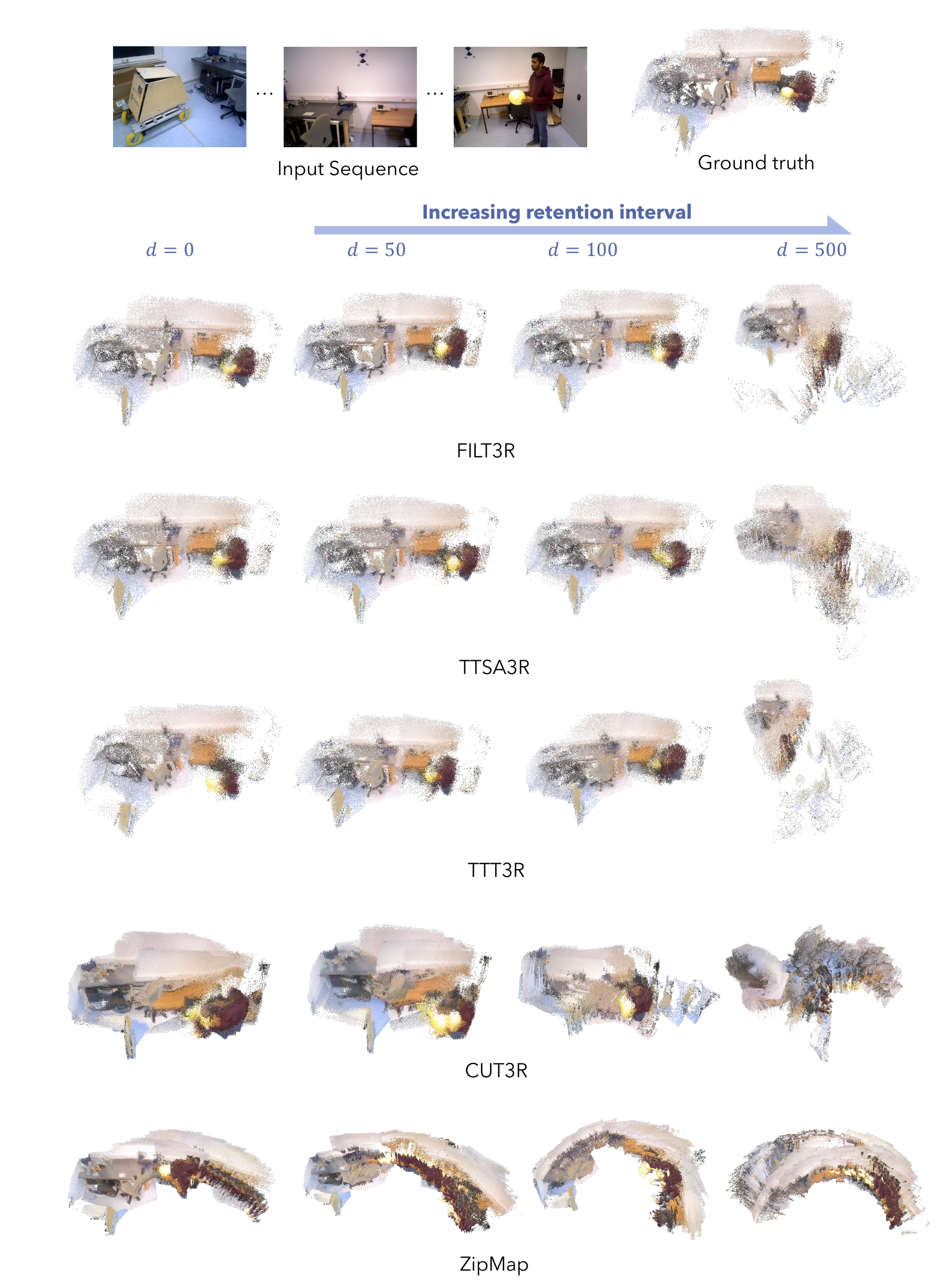}
    \caption{Qualitative examples of implicit-memory methods on Bonn persistence test.}
    \label{fig:supp_qual_bonn_imp}
\end{figure*}

\begin{figure*}
    \centering
    \includegraphics[width=0.8\linewidth]{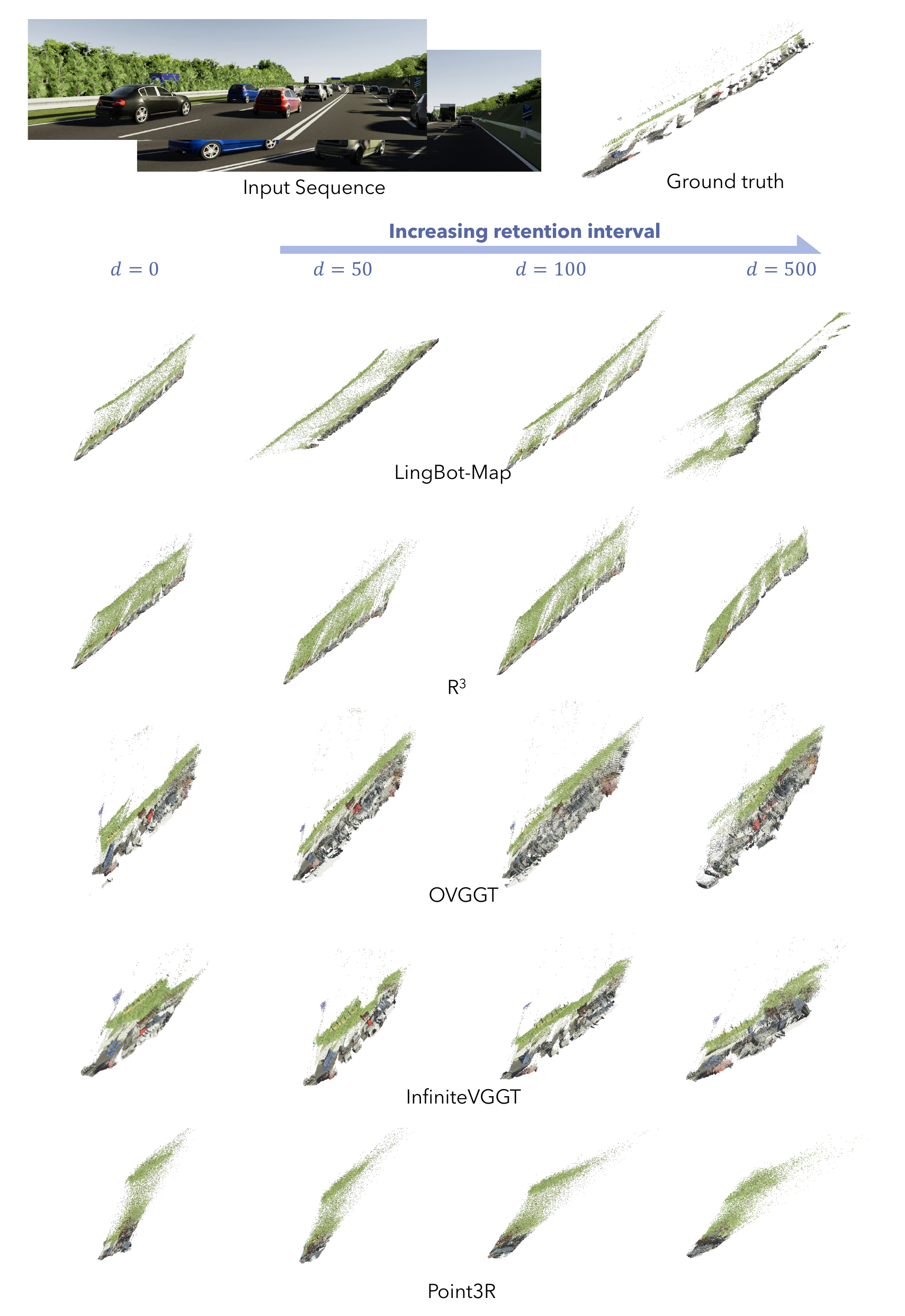}
    \caption{Qualitative examples of explicit-memory methods on VKITTI2 persistence test.}
    \label{fig:supp_qual_kitti_exp}
\end{figure*}

\begin{figure*}
    \centering
    \includegraphics[width=0.8\linewidth]{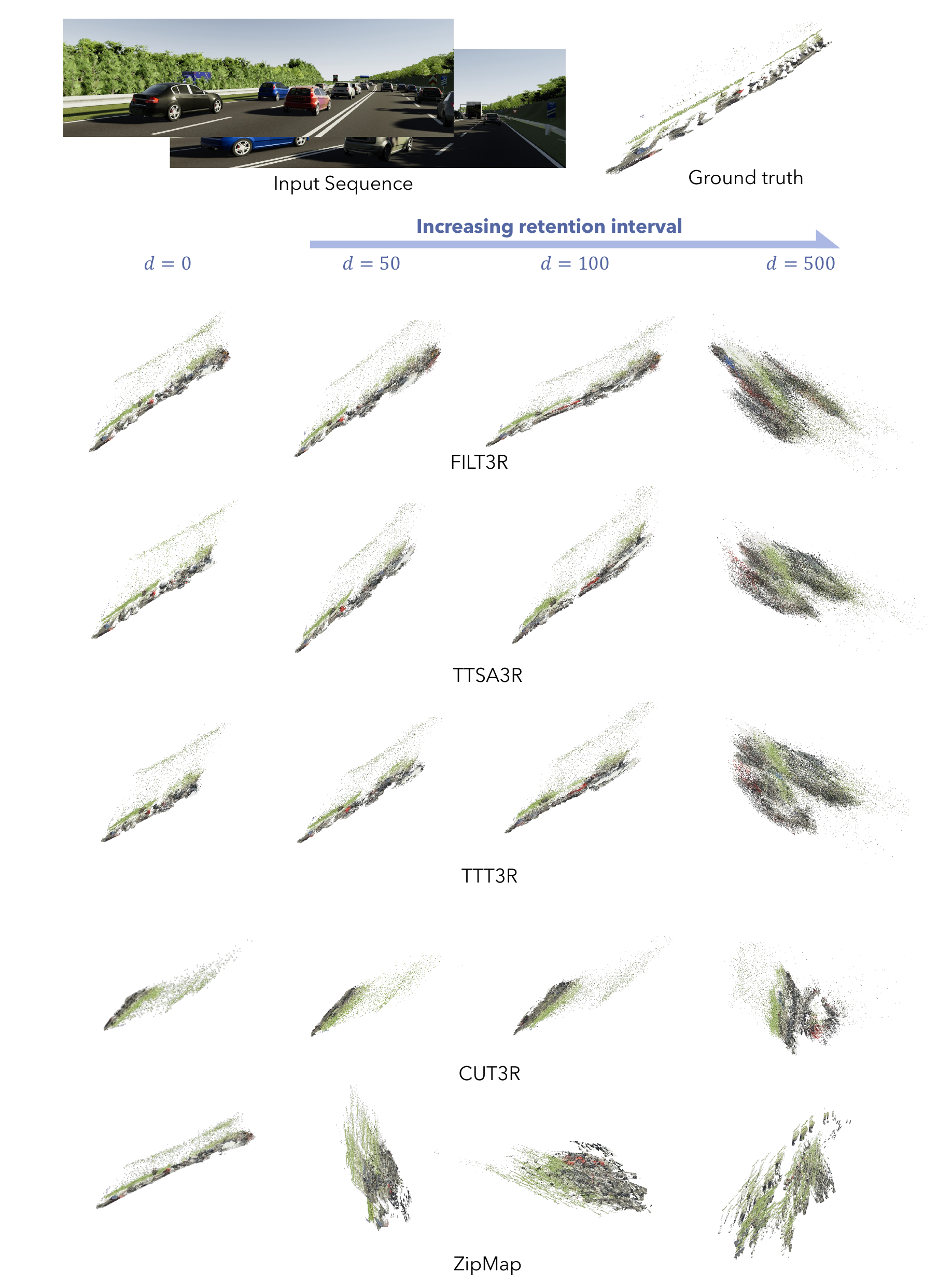}
    \caption{Qualitative examples of implicit-memory methods on VKITTI2 persistence test.}
    \label{fig:supp_qual_kitti_imp}
\end{figure*}

We present qualitative results of the persistence test in \Cref{fig:supp_qual,fig:supp_qual_7scenes_imp,fig:supp_qual_bonn_exp,fig:supp_qual_bonn_imp,fig:supp_qual_kitti_exp,fig:supp_qual_kitti_imp}. Explicit-memory methods preserve reconstruction quality even at a retention interval of $d=500$. Implicit-memory methods exhibit severe degradation at large intervals. For example, though FILT3R improves over CUT3R, TTT3R, and TTSA3R at $d=50$ and $d=100$, it degrades significantly at $d=500$.

\end{document}